%% file: CircuPlan.tex
\documentclass{article} 
\usepackage{CircuPlan,times}

\input{math_commands.tex}

\usepackage{hyperref}
\hypersetup{hidelinks}
\usepackage{url}
\usepackage{tabularx}
\usepackage{booktabs}
\usepackage{array}
\usepackage{graphicx}
\usepackage{xcolor}
\usepackage{colortbl}

\newcolumntype{L}{>{\raggedright\arraybackslash}X}

\title{\upshape CircuPlan: Circulation-First Language-to-Building \\ Generation for Multi-Storey Public Architecture}

\author{Xuyou Yang, Immanuel Koh \\
Singapore University of Technology and Design \\
\texttt{xuyou\_yang@mymail.sutd.edu.sg}\\
\texttt{immanuel\_koh@sutd.edu.sg}\\
}

\CircuPlanFinalCopy 
\renewcommand{\headrulewidth}{0.4pt}
\begin{document}

\maketitle
\fancyhead{}
\fancyhead[L]{\normalfont\scriptsize\textcolor{gray!75}{CircuPlan: Circulation-First Language-to-Building Generation for Multi-Storey Public Architecture}}
\thispagestyle{plain}
\begin{abstract}
Floor-plan generation in architecture has focused largely on single-storey houses and apartments. Language-driven generators built for robot navigation have extended it to multi-storey public buildings, yet a route a robot can traverse is not necessarily one that occupants would accept. Patients may have to pass through a staff restroom to reach a consultation room, and stairwells can be too small for their flights and landings. We present \textbf{CircuPlan}, a language-driven method that plans room access and vertical circulation together when generating multi-storey public buildings. From a text prompt, CircuPlan determines which space each room opens onto and reserves enough shared wall for the entrance. It aligns stair cores across storeys and sizes them according to floor height. As it subdivides each floor, it can revise earlier partitions to keep every room accessible and well proportioned. Across 100 briefs spanning ten building types and two to six storeys, CircuPlan completed 78 buildings with 306 floors. In these plans, none of the 2,865 audited rooms requires passing through an unrelated room, compared with 33\% of rooms (1,035 of 3,120) in buildings generated by the original pipeline for robot navigation. All 84 stair cores meet the minimum size required by their floor height. By designing circulation first and verifying it throughout, CircuPlan turns LLM-generated layouts from plausible pictures into editable, checkable starting points for multi-storey public building design.
\end{abstract}

\section{Introduction}

 In a public building, for example, a clinic, a library or a dormitory, how people move from the entrance to each room shapes privacy, safety, wayfinding and daily operation. Hospital layout research ties circulation to staff efficiency and patient wayfinding~\citep{bayraktar2024hospital,jia2023sdss}, and people get lost when circulation is unclear~\citep{carlson2010lost}.

Generative AI for floor plans in architecture has advanced quickly, but most of it targets single apartments. Graph-conditioned GANs, diffusion models~\citep{housegan,housegan++,graph2plan,housediffusion,gsdiff} and recent LLM-based generators~\citep{housetune,fpds,lara2026rlvr,housemind} learn from residential datasets such as RPLAN~\citep{rplan}. Public buildings are larger, span several floors, and serve many unrelated occupants. Connecting entrances, corridors and vertical cores across floors makes circulation more complex. Public buildings also have stricter access and privacy requirements. For example, visitors must be able to reach their destinations without passing through private rooms or staff-only areas.

MANSION~\citep{mansion} is a recent language-driven generator of whole multi-storey buildings. Its strengths are real. It needs no training data, plans a whole building from one prompt, keeps stairs and lifts aligned across floors, and covers offices, hospitals, schools and supermarkets. However, MANSION was designed for embodied-AI simulation. Its floor plans are evaluated by overlap (IoU) with residential benchmarks~\citep{mansion}, and a room only needs to be reachable. Reachable is not the same as usable. In MansionWorld we find consultation rooms entered only through a staff restroom or a utility closet, and dormitory rooms entered only through another bedroom (Section~\ref{sec:failure}).

CircuPlan makes the following architectural contributions by extending MANSION. We describe them in the order in which a designer plans, checks and edits circulation.

\begin{enumerate}
  \item \textbf{Circulation as an explicit design input.} We introduce an access diagram that the LLM must plan and a validator enforces. The diagram assigns each space an access role and specifies where each room is entered from and whether the entrance is a door or an open passage. Access and floor subdivision are separate edge types, so grouping rooms never implies walking through them. The diagram fixes how occupants reach each room and which spaces they may pass through on the way.
  \item \textbf{Circulation-first floor layout.} Before any room is placed, a corridor linking the entrance to every stair and lift is reserved. A zone is accepted only if it has enough corridor frontage for all of its rooms, and each room's entrance wall is reserved as the floor is subdivided. Room growth follows the programme areas, within limits on elongation and minimum width. When rooms cannot fit, the solver extends the corridor into a deep zone or revises the parent partition.
  \item \textbf{Vertical circulation sized from the section.} Stair cores are sized from the floor height, including risers, goings, flight widths and landings. Stairs and lifts keep the same footprint on every floor, so vertical circulation stacks through the building.
  \item \textbf{Verification of openings and routes.} Once a floor plan has been saved, the renderer can place openings on the reserved walls and check public routes against the access diagram. In furnished scenes it can also check that furniture leaves doorways and routes clear.
  \item \textbf{Controllable, editable outputs.} Users set the number of floors, the footprint and room counts per floor. The programme, access diagram, and floor plans are saved as readable files that designers can inspect, edit and reuse.
\end{enumerate}

For architecture, the result is a generator whose plans can be judged by the criteria architects already use, and a case for making circulation a standard check for any generated building.


\section{Related work}

To our knowledge, no existing method combines public building types, several floors, language control, editable output and a guarantee that each room opens directly onto the space specified in the access diagram. Table~\ref{tab:related} compares representative methods on these points.

\paragraph{Rule-based and procedural layout.} Early systems optimised layouts against explicit rules~\citep{merrell2010} or grew rooms on a grid~\citep{lopes2010}. Some procedural methods insert corridors to connect rooms~\citep{marson2010}. They give strong control but need hand-written rules for each building type. MANSION's floor solver extends constrained growth~\citep{lopes2010}, and so does ours.

\paragraph{Floor-plan generation.} Graph-conditioned methods translate room adjacencies into geometry, while language-driven methods let designers specify rooms and their relationships in a written brief. Most of this work has focused on housing~\citep{layoutreview,rplan}. Even when a model is given the desired connections, the geometry can fail to realise them; a predicted door may fall outside the wall shared by the two rooms it is meant to connect~\citep{markupplan}. Recent work incorporates corridor connectivity into apartment layout generation~\citep{colayout}, and text-to-BIM systems allow designers to inspect and edit the resulting building elements~\citep{text2bim,text2layout}. Table~\ref{tab:related} compares these capabilities across systems.

\paragraph{Public buildings.} \citet{han2024nursing} fine-tune Stable Diffusion to generate hospital nursing-unit block plans from a boundary; 82\% met their criteria for standard units. Reviews of hospital layout design~\citep{bayraktar2024hospital,jia2023sdss} describe optimisation and decision-support methods built on adjacency, flows and visibility rather than generative models. WAFFLE~\citep{waffle} collects about 20,000 plans of many building types and can generate plan images by type, but not structured, usable plans.

\paragraph{Embodied-AI environment generators.} Holodeck~\citep{holodeck} uses an LLM to plan rooms, doors and objects for simulation scenes. MANSION~\citep{mansion} extends this to whole buildings with an LLM-driven bubble diagram and a constrained-growth solver, and adds an agent that edits scene contents from open-vocabulary commands. Both optimise for navigable, diverse simulation environments. CircuPlan retains MANSION's language-driven programme and grid-based growth, but specifies which spaces may serve as routes to other rooms, how much plan area the stair requires, and which room shapes and entrances the solver may accept.

\begin{table*}[t]
\centering
\footnotesize
\setlength{\tabcolsep}{2.5pt}
\caption{Representative floor-plan generators. Access indicates whether the generator guarantees that each room opens directly onto the space specified for its entrance.}
\label{tab:related}
\begin{tabularx}{\textwidth}{@{}>{\raggedright\arraybackslash}p{2.35cm}LLLcL>{\raggedright\arraybackslash}p{1.2cm}@{}}
\toprule
System & Approach & Input & Building type & Floors & Output & Access \\
\midrule
House-GAN++ \citeyearpar{housegan++} & GAN & Bubble diagram & Homes & 1 & Raster masks & No \\
House\-Diffusion \citeyearpar{housediffusion} & Diffusion & Bubble diagram & Homes & 1 & Vector plan & No \\
GSDiff \citeyearpar{gsdiff} & Diffusion + Trans\-former & Constraints (opt.) & Homes & 1 & Vector walls & No \\
Chat\-House\-Diffusion \citeyearpar{chathousediffusion} & LLM + diffusion & Text & Homes & 1 & Raster plan & No \\
HouseTune \citeyearpar{housetune} & LLM + diffusion & Text & Homes & 1 & Plan & No \\
House\-Mind \citeyearpar{housemind} & Multimodal LLM & Text + outline & Homes & 1 & Edited plan & No \\
Lara et al. \citeyearpar{lara2026rlvr} & Fine-tuned LLM + RL & Bubble diagram + numbers & Homes & 1 & JSON plan & No \\
Co-Layout \citeyearpar{colayout} & LLM + integer programming & Text & Apartments & 1 & Layout + 3D scene & No \\
Text2BIM \citeyearpar{text2bim} & LLM agents & Text & Housing, offices, civic buildings & 1+ & Native BIM model & No \\
Han and Chen \citeyearpar{han2024nursing} & Fine-tuned Stable Diffusion & Boundary & Hospital nursing units & 1 & Raster block plan & No \\
Holodeck \citeyearpar{holodeck} & LLM + solver & Text & Homes, varied scenes & 1 & Simulator scene & No \\
MANSION \citeyearpar{mansion} & LLM (constrained growth) & Text & Offices, hospitals, schools, dorms, shops & multi & Editable scene & No \\
\midrule
\textbf{CircuPlan (ours)} & LLM (circulation growth) & Text  & Public buildings & Multi & Pro\-gramme, graph, plans & \textbf{Yes} \\
\bottomrule
\end{tabularx}
\end{table*}

\section{Why generated buildings fail at circulation}
\label{sec:failure}

\begin{figure}[t]
\centering
\includegraphics[width=0.9\textwidth]{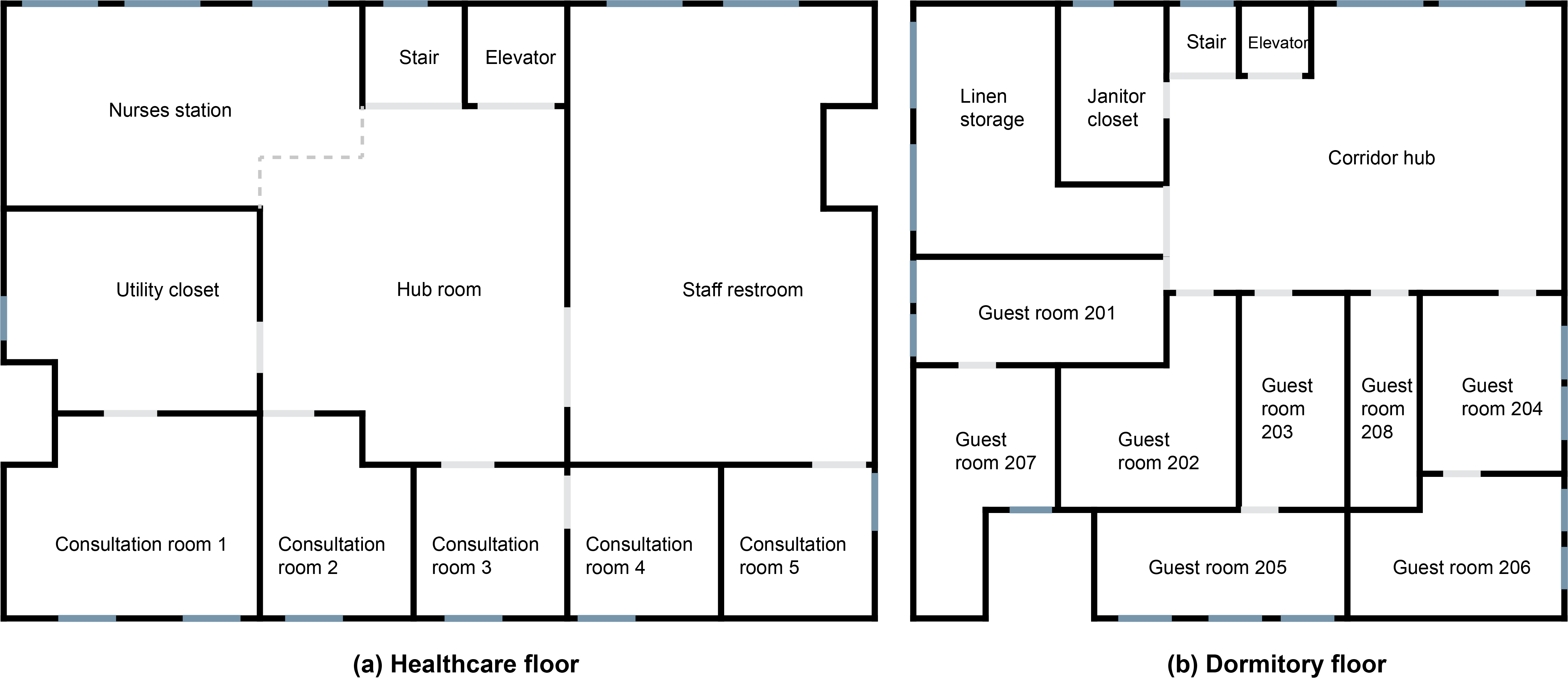}
\caption{Two MansionWorld floors that pass reachability but fail circulation. (a) Consultation rooms 1, 4 and 5 are entered through a utility closet, consultation room 3 and the staff restroom. (b) Guest rooms 205, 206 and 207 are entered through rooms 203, 204 and 201.}
\label{fig:failures}
\end{figure}

In MansionWorld, rooms can be reachable from the entrance and still be entered through spaces no visitor should cross (Figure~\ref{fig:failures}): on a healthcare floor, consultation room~1 is entered only through the utility closet, room~4 only through room~3, and room~5 only through the staff restroom. On a dormitory floor, three guest rooms are entered only through other residents' rooms, without touching the corridor at all. These failures follow from three design choices in MANSION~\citep{mansion}. First, an edge in its bubble diagram means only that an adjacency or connectivity relation should exist, so sharing a wall is not distinguished from having a door, and no rule requires a room to connect to circulation. Second, its floor solver scores candidate partitions on area error, seed distance, extra corners and contact with the outer wall, with no reward for corridor frontage, which pulls rooms away from the corridor. Third, doors are placed last, under a topology already fixed, so a room that borders only other rooms can only be entered through one of them. Its evaluation metrics, IoU against residential plans and agent navigation success, cannot detect any of this. However, an architect would reject such plans at first glance.

\section{CircuPlan: planning access, sizing cores and fitting rooms}
\label{sec:method}

\begin{figure}[t]
\centering
\includegraphics[width=\textwidth]{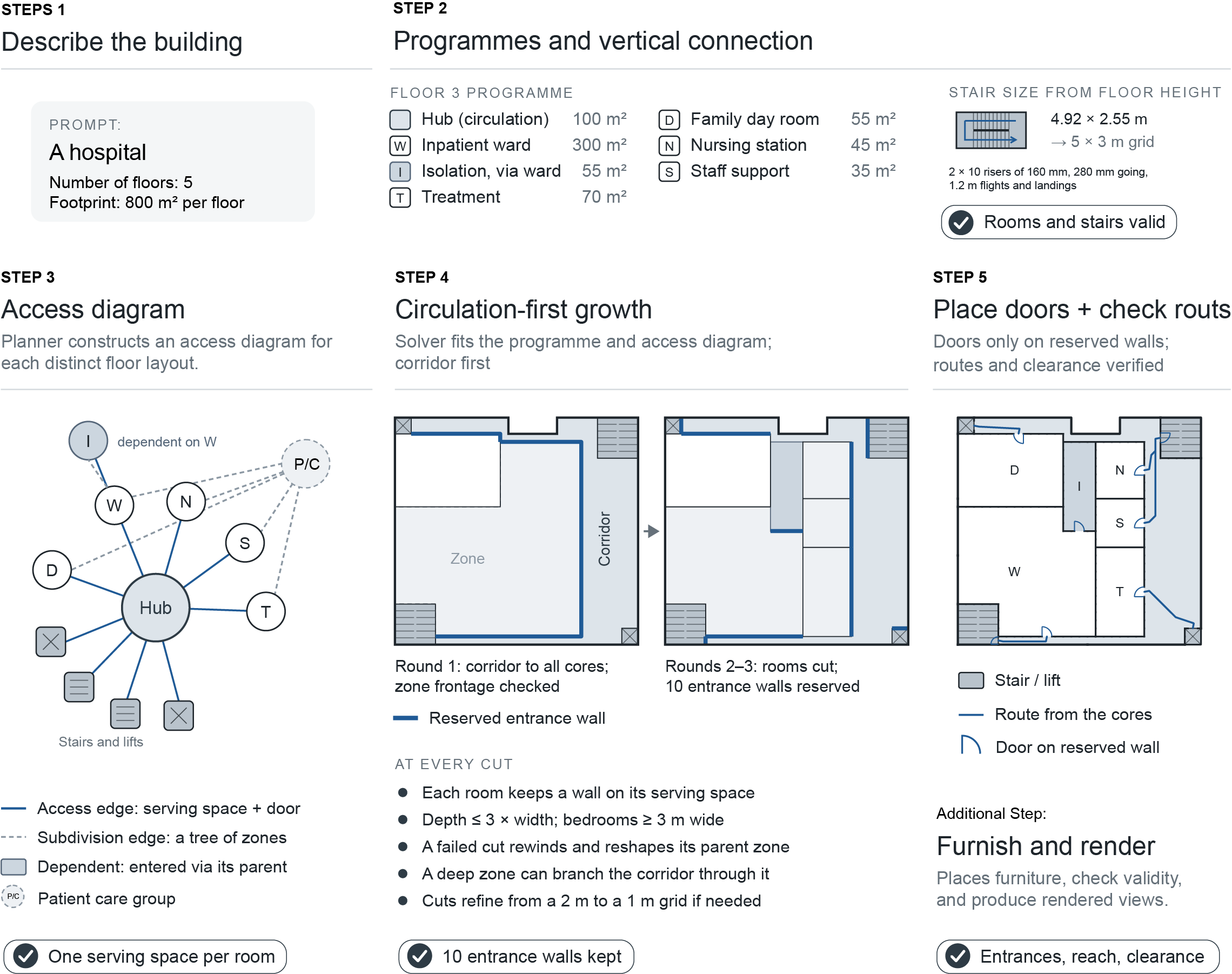}
\caption{CircuPlan workflow. The architectural design ends with opening placement and route verification. The planner can revise an invalid programme or access diagram, and the layout solver can revisit an earlier partition. Furnishing and rendering are optional downstream operations.}
\label{fig:pipeline}
\end{figure}

CircuPlan keeps the language-driven, training-free pipeline and changes what is planned and checked. The programme fixes room-area targets and the stair geometry sets the minimum core footprint. The access diagram then determines which walls rooms must touch. The solver checks that each room retains enough shared wall for its planned entrance. Steps 1--4 produce the saved plans evaluated in Section~\ref{sec:experiments}. Step 5 is a downstream operation that places the specified openings and checks routes (Figure~\ref{fig:pipeline}).

\subsection{Step 1: describe the building}

The user gives a prompt, e.g. "A university dormitory", a floor count, a target footprint per floor in square metres, and optionally the number of rooms per floor. Here a room is any functional space such as a bedroom, classroom, office, consultation room or bathroom, including private rooms entered through another room, such as an en-suite. Corridors, lobbies, stairs, lifts and voids are not counted. Room counts can be left to the LLM, set once for all floors, or listed per floor.

\subsection{Step 2: plan the programmes and fix the vertical cores}

The LLM proposes a building programme: for each floor, a list of rooms with areas and an access role. The programme names the circulation hub first on each floor. It also supplies the target room areas used in growth. A validator checks the programme: unique room IDs, a circulation hub first, and the exact room count requested for each floor, copied floors included. If it fails, the error is returned to the LLM for one more attempt.

Stair and lift positions are fixed and aligned across floors. CircuPlan sizes the minimum grid reservation from the floor height. The solver considers both orientations near the proposed stair position and retains the stairwell if the planner has already reserved a suitable space, otherwise the solver looks near the proposed location for a space that fits.

\subsection{Step 3: plan how each room is reached}

The planner constructs an access diagram for each distinct floor layout. A programme entry can refer to an earlier floor for reuse. Each space has one role:
\begin{itemize}
  \item \textbf{Circulation}: shared, walkable space such as a hub, corridor or lobby.
  \item \textbf{Destination}: a room in its own right, such as a bedroom, office or consultation room.
  \item \textbf{Dependent}: a private room entered only through its parent destination, such as an en-suite bathroom.
  \item \textbf{Void}: space no one walks through, such as an atrium opening.
  \item \textbf{Group}: a zone that will be divided into rooms. It never carries traffic.
  \item \textbf{Arrival}: a stair or lift, fixed in position.
\end{itemize}

The diagram has two kinds of edge. \textbf{Access} edges specify where each room is entered from and whether the entrance is a door or an open passage. \textbf{Subdivision} edges say how the floor is divided into zones and rooms, and form a tree of non-core spaces rooted at the hub. Each destination, dependent, arrival and non-hub circulation space has one incoming access edge. Groups and voids have none. An arrival defaults to the hub.

A validator enforces the circulation rules before room polygons are generated:
\begin{itemize}
  \item Destinations and arrivals are connected to a circulation space. Dependents are connected to their parent destination.
  \item Every traversable space has a chain of access edges back to the hub, so circulation spaces connect to the hub through circulation.
  \item A destination may have only dependent rooms as subdivision children. Each dependent room names the room from which it is entered. Voids are never subdivided. Every group contains real rooms.
  \item Each floor’s access diagram must show the same number of stairs and the same number of lifts as the floor plan.
  \item Room IDs, roles and areas match the programme, and a group's area is the sum of its rooms.
\end{itemize}

Because access and subdivision are separate, placing two rooms in the same zone never implies walking through one to reach the other. If validation fails, the LLM receives the error and redraws the diagram, up to three attempts.

\subsection{Step 4: grow the floor and reserve entrance walls}

Floor geometry grows on a grid inside the floor outline, zone by zone, as in constrained growth~\citep{mansion,lopes2010}. The solver fits the programme and access diagram to the same partition.

\paragraph{Corridor reservation.} A corridor is laid before rooms are seeded. A straight spine is sampled along one axis and extended both ways, then branches connect it to every stair and lift, and on the ground floor to the exterior wall. Floors that cannot reach every arrival are rejected.

\paragraph{Frontage capacity.} Each candidate partition must tile the outline with no gaps or overlaps. For every pair of zone and circulation space, the shared wall must offer at least as many distinct entrance slots as there are rooms behind it that need an entrance. A zone must also be large enough to seed all of its rooms. Zones that would hide many rooms behind a short wall are rejected early, before they are subdivided.

\paragraph{Entrance-preserving subdivision.} When the spaces from which rooms will be entered already border the zone, the solver first tries straight cuts that retain frontage and room proportions, prioritising cuts close to programme areas. If these fail and the rooms share one circulation space, it can extend a branch into the zone and divide rooms between the two sides of a double-loaded corridor. If neither arrangement fits, each room is matched to its own doorway cell on the shared wall specified for its entrance, using augmenting paths so that one room cannot take another's only entrance, and rooms grow compactly from those cells. For each access edge, the longest shared wall run is then recorded as that room's required entrance.

\paragraph{Room proportions and failed cuts.} For occupied rooms, the default maximum ratio of length to average width is 3:1, and the 3.0\,m minimum average width applies to room identifiers containing the word ``bedroom'' or ``bedrooms''. For a polygon of area $A$, length $L$ is the longer side of its axis-aligned bounding box and average width is $A/L$. Both thresholds are adjustable and apply to copied floors as well. If frontage-preserving subdivision fails for a grouping zone on a grid coarser than 1\,m, the solver retries that partition at 1\,m before falling back to seeded growth. If the rooms still cannot fit, it can return to the round that created the parent zone, exclude the failed shape and recompute subsequent rounds. This lets the solver change the wall that limits a room's width or frontage. Exhausting the retry budget rejects the floor.

\subsection{Step 5: place openings and check routes}

Step 5 places each required door or open frame on its reserved wall and builds a navigation graph with stair and lift links. It checks graph connectivity and audits the routes. A separate check follows public passages and vertical links from the exterior to every circulation space and arrival. If route or access validation fails, the openings can be shifted along the approved walls, trying the midpoint and then the two quarter positions.

\section{Experiments}
\label{sec:experiments}

We compare CircuPlan with MANSION, focusing on assessing room access, stair dimensions and room proportions in the saved plans.

\subsection{Experimental setup}
We ran both generators on the same 100 briefs. The schedule covers ten public building types spanning community centres, healthcare centres, hospitals, hotels, laboratory buildings, primary schools, public libraries, spas, university dormitories and office buildings. Each type occurs twice at each height from two to six storeys, giving ten cases per type and 20 per floor count. Target footprints range from 200 to 1,000\,m$^2$ per floor in 100\,m$^2$ increments. Target floor area per building ranges from 400 to 6,000\,m$^2$, with 244,600\,m$^2$ in total scheduled across the 100 briefs.

\paragraph{Batch configuration.} We use \texttt{gpt-5.6-luna} for both generators. With batch seed 42, the runner shuffles the balanced type--storey pairs and draws a footprint and an integer geometry seed from 1 to 999,999 for each brief, uniformly with replacement. MANSION replays CircuPlan's \texttt{schedule.csv}, including briefs that CircuPlan failed to complete. Each row fixes the prompt, storey count, target footprint and geometry seed. 

\paragraph{Generation and completion.} CircuPlan allows up to two attempts per building programme and three per access diagram. The solver allows up to 2,000 trials per seeded growth search. Each floor has a separate subdivision budget of one initial attempt and up to two retries, which can revisit earlier cuts. A brief counts as complete once the generator saves a floor plan for every requested storey. Door placement, furnishing and validation of the rendered scene are optional downstream operations.

\paragraph{Room access.} The access results in Tables~\ref{tab:batch-results} and~\ref{tab:batch-types} use the same geometry graph construction for both generators. On each floor, a straight shared wall segment at least 1\,m long counts as a possible passage, regardless of recorded door positions. The graph links the exterior to a ground-floor hub with sufficient frontage and joins consecutive storeys at coincident stair or lift footprints of the same type. The audit reports reserved or placed openings separately when available.

We assess functional rooms with polygons on every completed floor, including copied floors. A destination must be reachable from the exterior through public circulation. A dependent room may also be entered through its designated parent. A reachable room counts as requiring unrelated transit if every route passes through an unrelated room. We count unreachable rooms separately. CircuPlan supplies access roles explicitly. For MANSION, the audit infers roles from room labels and plan information.

\begin{table}[b]
\centering
\caption{Main results across 100 shared building briefs. Bold counts indicate the better rate in each row. The shaded row compares room access on the 74 briefs both generators completed.}
\label{tab:batch-results}
\definecolor{resultTint}{HTML}{E7EEF2}
\setlength{\tabcolsep}{5pt}
\renewcommand{\arraystretch}{1.25}
\begin{tabularx}{\linewidth}{@{\hspace{5pt}}Xrrrr@{\hspace{5pt}}}
\toprule
\textbf{Measure} &
\multicolumn{2}{c}{\textbf{CircuPlan}} &
\multicolumn{2}{c}{\textbf{MANSION}} \\
\midrule
& Count & Applicable & Count & Applicable \\
\midrule
Buildings completed & 78 & 100 & \textbf{95} & 100 \\
\addlinespace[3pt]
Rooms requiring transit through an unrelated room & \textbf{0} & 2,865 & 1,035 & 3,120 \\
\rowcolor{resultTint}
\hspace{0.6em}\textit{On the 74 shared completions} & \textbf{0} & 2,687 & 686 & 2,255 \\
Unreachable rooms & \textbf{0} & 2,865 & 38 & 3,120 \\
\addlinespace[3pt]
Stair footprints at least $3\times5$\,m & \textbf{84} & 84 & 0 & 112 \\
Rooms with length-to-average-width ratio above 3 & \textbf{0} & 2,863 & 188 & 3,003 \\
\bottomrule
\end{tabularx}
\end{table}

\subsection{Access evaluation}
CircuPlan completed 78 of the 100 briefs and MANSION completed 95. However, in MANSION, 1,035 of 3,120 audited rooms (33.2\%) could be reached only through another room outside the permitted route, and 38 rooms were unreachable (Table~\ref{tab:batch-results}). The access problem occurred in all ten building types (Table~\ref{tab:batch-types}). Across the five floor-count groups, the share of affected MANSION rooms ranged from 23\% to 39\%, with no clear trend by building height. It affected 205 of 470 hotel rooms (43.6\%) and 98 of 226 office rooms (43.4\%). Even in laboratories, which had the lowest share, it affected 61 of 282 rooms (21.6\%). The median share per completed MANSION building was 25\%, and the highest was 84\%.

CircuPlan recorded no such transit failures or unreachable rooms among 2,865 audited rooms. Of these rooms, 214 (7\%) were designated as dependent. For example, entering an en-suite through its designated bedroom is permitted by the audit. Because the generators completed different subsets of the schedule, we repeated the transit comparison on the 74 cases both completed. MANSION still required transit through another room for 686 of 2,255 rooms (30.4\%), compared with 0 of 2,687 for CircuPlan.

\begin{table}[tbp]
\centering\small
\setlength{\tabcolsep}{3pt}
\caption{Task completion and access by building type (ten briefs per type). In each audit, affected rooms require transit through an unrelated room. Affected buildings contain at least one such room. Room percentages refer to audited rooms. The Buildings columns report affected building counts.}
\label{tab:batch-types}
\renewcommand{\arraystretch}{1.08}
\begin{tabular*}{\linewidth}{@{\extracolsep{\fill}}l@{\hspace{1.1em}}rr@{\hspace{1.4em}}rr@{\hspace{1.4em}}rr@{}}
\toprule
& \multicolumn{2}{c}{Completed} & \multicolumn{2}{c}{CircuPlan access audit} & \multicolumn{2}{c}{MANSION access audit} \\
\cmidrule(lr){2-3}\cmidrule(lr){4-5}\cmidrule(l){6-7}
Type & CircuPlan & MANSION & Rooms & Buildings & Rooms & Buildings \\
\midrule
Hotel & 6 & 10 & 0 (0\%) & 0 & 205/470 (44\%) & 9 \\
Office & 10 & 10 & 0 (0\%) & 0 & 98/226 (43\%) & 9 \\
Spa & 5 & 9 & 0 (0\%) & 0 & 116/292 (40\%) & 8 \\
Healthcare centre & 6 & 9 & 0 (0\%) & 0 & 120/312 (38\%) & 9 \\
Hospital & 8 & 10 & 0 (0\%) & 0 & 117/367 (32\%) & 10 \\
University dormitory & 9 & 9 & 0 (0\%) & 0 & 124/391 (32\%) & 7 \\
Public library & 8 & 10 & 0 (0\%) & 0 & 68/243 (28\%) & 10 \\
Primary school & 9 & 8 & 0 (0\%) & 0 & 66/269 (25\%) & 8 \\
Community centre & 8 & 10 & 0 (0\%) & 0 & 60/268 (22\%) & 10 \\
Laboratory building & 9 & 10 & 0 (0\%) & 0 & 61/282 (22\%) & 9 \\
\bottomrule
\end{tabular*}
\end{table}

\subsection{Geometric completion}
The 78 completed CircuPlan buildings contain 2,865 functional rooms across 306 floors, with a total floor area of 171,332\,m$^2$. Table~\ref{tab:plan-inventory} describes the scale of these buildings, the sizes and proportions of their rooms, and the stairs and lifts connecting their floors in detail. It illustrates that CircuPlan handles buildings from small to large, and keeps rooms well proportioned.

\begin{table}[htbp]
\centering\small
\caption{Geometry measured from the saved plans of the 78 completed CircuPlan buildings.}
\label{tab:plan-inventory}
\renewcommand{\arraystretch}{1.08}
\begin{tabularx}{\linewidth}{@{}Lr@{\hspace{1.6em}}Lr@{}}
\toprule
Measure & Value & Measure & Value \\
\midrule
Floors generated & 306 & Smallest room area (m$^2$) & 2.0 \\
Total generated floor area (m$^2$) & 171,332 & 10th percentile of room area (m$^2$) & 10.0 \\
Functional rooms & 2,865 & Median room area (m$^2$) & 30.0 \\
Minimum rooms per building & 10 & 90th percentile of room area (m$^2$) & 106.0 \\
Median rooms per building & 31.5 & Median absolute percentage error in room area & 31\% \\
Maximum rooms per building & 130 & Mean absolute percentage error in room area & 53\% \\
Minimum rooms per floor & 4 & Rooms within 20\% of target area & 38\% \\
Median rooms per floor & 8.0 & Median room aspect ratio & 1.78 \\
Maximum rooms per floor & 29 & Maximum room aspect ratio & 3.0 \\
Dependent rooms & 214 & Stairs & 84 \\
Share of rooms designated as dependent & 7\% & Lifts & 46 \\
\bottomrule
\end{tabularx}
\end{table}

All 84 CircuPlan stairs had a footprint of at least $3\times5$\,m in either orientation. Of these, 66 measured $3\times5$\,m, 12 measured $5\times5$\,m and six were larger. In contrast, all 112 MANSION stairs occupied only $2\times2$\,m. Among rooms assessed for proportions, none of 2,863 CircuPlan rooms exceeded a 3:1 length-to-average-width ratio. MANSION exceeded it in 188 of 3,003 rooms (6.3\%) across 65 of its 95 completed buildings, with the largest observed ratio of 7.5:1. However, controlling elongation still leaves practical problems. Room areas frequently departed from the programme. Median absolute percentage error was 31\% for both generators, and mean error was 53\% for CircuPlan and 41\% for MANSION. 

\begin{figure}[tbh]
\centering
\includegraphics[width=\linewidth]{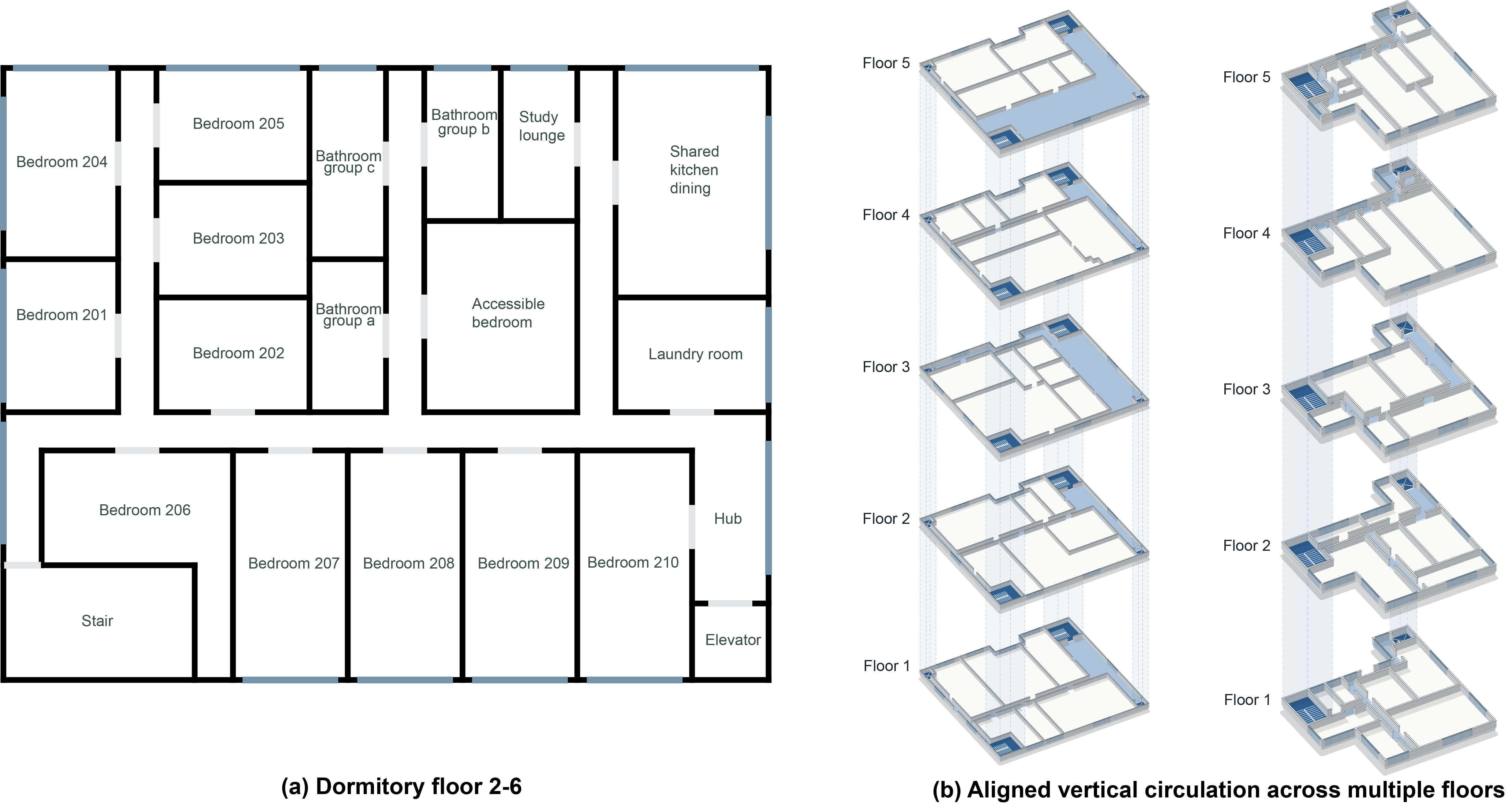}
\caption{(a) A typical dormitory floor generated by CircuPlan. Bedrooms open directly onto shared circulation. (b) Stacked floor plans show how the vertical cores align across storeys.}
\label{fig:generated-access}
\end{figure}
In Figure~\ref{fig:generated-access}(a), residents can reach their bedrooms from the corridor without crossing another bedroom. The generator keeps the vertical cores at the same plan locations on successive floors, allowing each floor's circulation to connect to the storey above or below (Figure~\ref{fig:generated-access}(b)).
\section{Discussion}
\label{sec:discussion}

The audit measures whether the saved geometry permits an appropriate route. A shared wall may accommodate a doorway even if the final design places the door elsewhere. Original MANSION also requires access roles to be inferred from room labels. The reported rates therefore describe potential access under the same passage rule for both generators. The dimensional results have a similarly specific interpretation. Sizing a return stair from floor height reserves space that would otherwise be available for rooms. Its footprint alone cannot establish evacuation capacity, accessibility or compliance with a local building code. At room scale, a maximum aspect ratio leaves open the question of whether a room can accommodate its intended use. Assigning dimensional requirements to explicit room functions would make the coverage of that rule easier to verify.

The floor-plan comparison evaluates programming, core sizing, subdivision and entrance reservation together. It cannot estimate the contribution of each change to access quality or completion. A targeted follow-up would record the first failed constraint and the partition at which the retry budget was exhausted, then rerun the same briefs while varying frontage reservation, corridor branching and backtracking individually. This would help distinguish a difficult brief from a feasible layout that the current search fails to find.

\section{Conclusion}
\label{sec:conclusion}

In a multi-storey public building, the route to a room matters as much as its position. CircuPlan makes these relationships part of the initial layout. It reserves wall space for each planned entrance and sizes and aligns stair cores across floors, so horizontal and vertical circulation shape how much space is available for rooms. Across 78 completed buildings, the floor-plan audit found that all 2,865 rooms could be reached without passing through an unrelated room. For architects, the resulting plans offer an editable starting point for reviewing shared routes, privacy and stair footprints early in design. Fitting those routes and cores while meeting the room areas in the brief remains a challenge, particularly if the generator is to complete more large-footprint buildings.

\clearpage
\bibliographystyle{CircuPlan}
\bibliography{CircuPlan}

\end{document}

%% file: math_commands.tex
\usepackage{amsmath,amsfonts,bm}

\def\eqref#1{equation~\ref{#1}}

\def\1{\bm{1}}

\DeclareMathAlphabet{\mathsfit}{\encodingdefault}{\sfdefault}{m}{sl}
\SetMathAlphabet{\mathsfit}{bold}{\encodingdefault}{\sfdefault}{bx}{n}

